\pdfoutput=1
\documentclass{article}
\usepackage{iclr2027_conference,times}

\usepackage{amsmath,amsfonts,bm}

\def\eqref#1{equation~\ref{#1}}

\def\1{\bm{1}}

\DeclareMathAlphabet{\mathsfit}{\encodingdefault}{\sfdefault}{m}{sl}
\SetMathAlphabet{\mathsfit}{bold}{\encodingdefault}{\sfdefault}{bx}{n}

\usepackage{hyperref}
\usepackage{url}
\usepackage{graphicx}
\usepackage{wrapfig}
\usepackage{booktabs}
\usepackage{colortbl}
\usepackage{multirow}
\usepackage{placeins}
\usepackage{float}

\title{Learning to Drive from the Future, Planning Trajectories in One Forward Pass}

\author{Chengrui Dong$^{1,2,3,}$\thanks{Equal contribution.}\phantom{$^{*}$}$^{,}$\thanks{Work done during an internship at Afari Intelligent Drive.}\phantom{$^{\dagger}$}, Qi Xu$^{2,}$\footnotemark[1]\;, Peidong Liu$^{2,}$\thanks{Corresponding author.} \\
$^{1}$Zhejiang University \quad $^{2}$Westlake University \quad $^{3}$Afari Intelligent Drive \\
{\small\texttt{\{dongchengrui,liupeidong\}@westlake.edu.cn, xuqiwhu@whu.edu.cn}}
}

\iclrfinalcopy
\begin{document}

\maketitle

\begin{abstract}
World--action models (WAMs) enrich autonomous-driving policies with future-state supervision, yet it remains unclear which future representations best support action learning and whether their benefits require future rollout or iterative action generation.
We introduce JEWAM, a Joint-Embedding World--Action Model for joint future-state and action learning, and use this framework to evaluate different visual representations.
Comparisons of features from ViT, MAE, CroCo v2, DINOv3, and V-JEPA under a shared interface show that representation choice substantially affects planning.
V-JEPA's predictive video features achieve the strongest planning results among the evaluated representations, motivating their adoption in the final model.
We further show that future-state supervision improves action learning while its benefits are retained with single-pass, action-only inference.
Direct full-horizon prediction outperforms the tested iterative variants at lower inference cost, supporting effective world--action learning without future rollout or iterative denoising at deployment.
Using only front-view camera observations, JEWAM achieves 90.98 EPDMS on NAVSIM v2 NavTest and 39.8 on NavHard.
Project page: \url{https://forgetable233.github.io/JEWAM/}.

\end{abstract}

\section{Introduction}

\begin{figure}[!ht]
    \centering
    \includegraphics[width=0.88\textwidth]{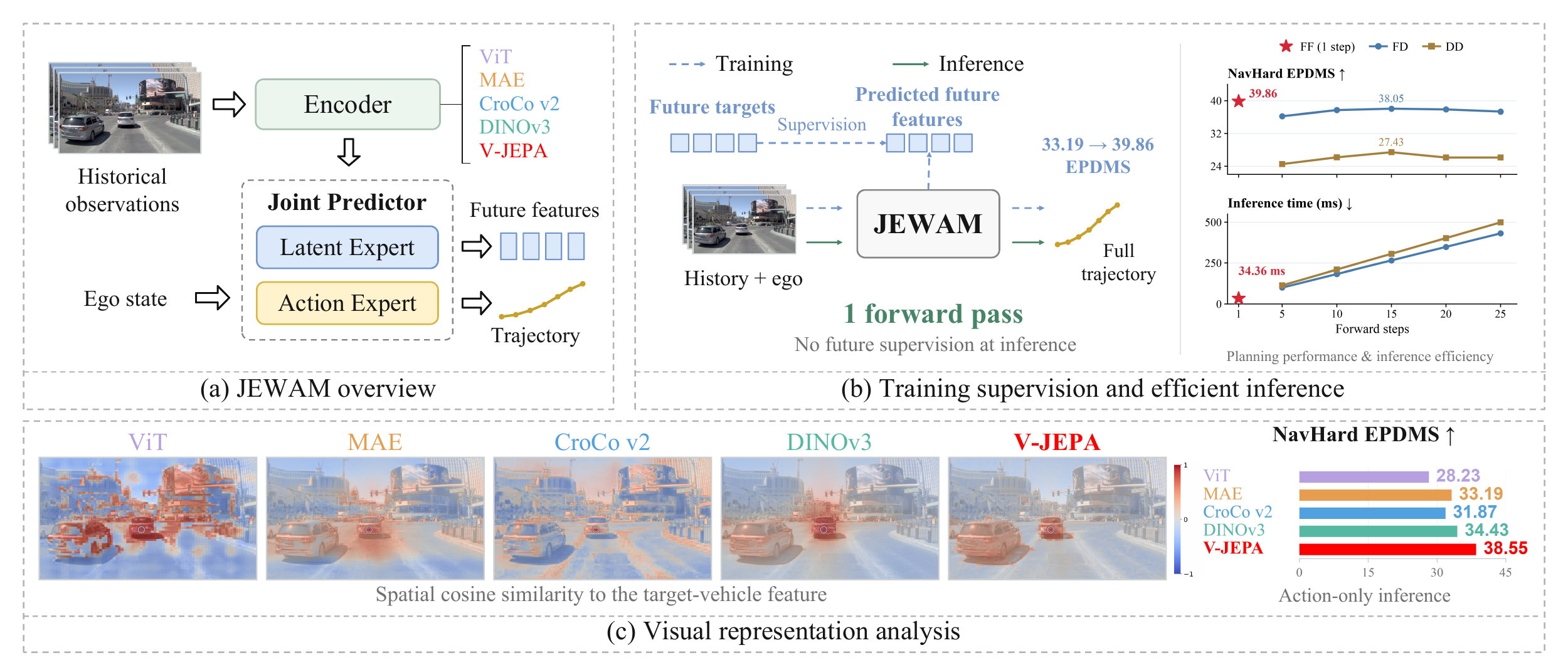}
    \vspace{-6pt}
    \caption{
    \textbf{Overview and key observations of JEWAM.}
    \textbf{(a)} JEWAM jointly predicts future features and trajectories, enabling a
    controlled comparison of ViT, MAE, CroCo v2, DINOv3, and V-JEPA representations.
    \textbf{(b)} Future features supervise training, whereas deployment performs
    single-pass, action-only prediction; predictor variants compare performance and
    inference efficiency.
    \textbf{(c)} Target-conditioned cosine similarity shows more distinctive spatial
    responses with V-JEPA, consistent with its stronger planning performance.
    }
    \label{fig:teaser}
\end{figure}

Driving policies must select actions that account for how the surrounding scene evolves.
World--action models (WAMs) support this goal by learning future world states alongside driving actions~\citep{drivelaw,drivewam,drivedreamer-policy,latentwam}.
Compared with direct observation-to-action learning~\citep{transfuser,vad,sparsedrivev2}, future-state prediction provides supervision about scene evolution beyond ego-trajectory labels.
A central question is which visual representations provide effective future-state supervision for action learning.

Video-generative WAMs provide dense supervision for motion and scene evolution by predicting future visual observations alongside actions~\citep{epona,drivelaw,drivewam,driveva}.
However, a visual-synthesis objective does not directly establish which aspects of that supervision improve trajectory planning~\citep{drivewam}.
When future video or actions are generated through iterative sampling at deployment, repeated model evaluations also increase inference cost~\citep{epona,drivelaw,drivewam,driveva}.
Recent work in autonomous driving and robotic manipulation shows that future prediction can improve action learning even when future outputs are omitted at inference~\citep{metis,latentwam,fastwam,gigaworldpolicy}.
These observations motivate examining both the representation used for future supervision and the computation required for action prediction at deployment.

Latent-predictive WAMs construct future-state targets in representation space without reconstructing future images~\citep{law,latentwam,drivefuture}.
However, these methods typically evaluate future prediction within their chosen latent spaces, leaving the effect of representation choice on action learning less clearly understood.
We therefore compare features from ViT~\citep{vit}, MAE~\citep{mae}, CroCo~v2~\citep{crocov2}, DINOv3~\citep{dinov3}, and V-JEPA~2.1~\citep{mur-labadia_v-jepa_2026} within a shared temporal world--action interface.
For each representation, the encoder supplies both historical context features and future-state targets, while the variants share the joint prediction setup and training budget.
This comparison examines the planning utility of predictive video features alongside features learned through image-based pretraining.

We introduce JEWAM, a Joint-Embedding World--Action Model for joint future-state and action
learning, and use it as a common framework to study these representation choices. During training,
a unified predictor uses historical observations and the current ego state to predict future-state
representations and full-horizon actions, with encoded future observations providing the representation
targets. Guided by the representation comparison, the final JEWAM model adopts V-JEPA-based
features. Following the asymmetric routing in Metis~\cite{metis}, action prediction does not
depend on future-state tokens. At inference, JEWAM removes the teacher and future-state prediction
branch and predicts the complete action horizon in one forward pass, without future rollout or
iterative denoising.
Figure~\ref{fig:teaser} provides an overview of JEWAM and summarizes our main analyses of
representation choice, future-state supervision, and prediction efficiency.

The representation study reveals substantial differences in planning performance across features.
With action-only inference, V-JEPA-300M exceeds DINOv3, the strongest image-pretrained baseline in our comparison, by 4.12 NavHard EPDMS points.
Complementary ablations show that, under matched training settings and action-only inference, adding the future-state training branch improves NavHard EPDMS from 33.19 to 39.86.
Feed-forward joint prediction also outperforms the evaluated iterative variants, with lower inference cost across the tested denoising budgets.

On NAVSIM~v2~\citep{navsimv2,navsim}, JEWAM achieves 90.98 EPDMS on NavTest and 39.8 on NavHard using only front-view camera observations.
These are the highest planning scores among the methods in our comparison tables for these two benchmarks.

Our contributions are summarized as follows:

\begin{itemize}
    \setlength{\itemsep}{0pt}
    \setlength{\parsep}{0pt}
    \setlength{\topsep}{2pt}
    \item We introduce JEWAM, a joint-embedding world--action model that learns future-state representations and full-horizon actions with V-JEPA-based supervision and supports action-only inference in a single forward pass.
    \item We compare five visual representations under a shared temporal world--action interface to evaluate how feature choice affects planning, complemented by ablations of future-state supervision and feed-forward versus iterative prediction.
    \item Using only front-view camera observations, JEWAM achieves the highest planning scores in our NAVSIM~v2 NavTest and NavHard comparison tables while predicting full-horizon trajectories in a single forward pass.
\end{itemize}

\section{Related Work}

\subsection{Video-Generative World--Action Models}
World models predict future scene evolution through video generation and compact scene representations~\citep{wan2025,cosmos2025,li2026neuworld}. Building on this idea, video-generative driving WAMs couple future visual prediction with action learning through autoregressive video--action modeling~\citep{drivinggpt,vavim}, joint future-frame and action prediction~\citep{pwm,uni-world,drivewam,driveva}, or separate video and trajectory branches~\citep{epona,drivelaw}. Some also predict depth alongside future video~\citep{drivedreamer-policy,explorevla}. However, visual supervision need not imply visual rollout at deployment. DriveVLA-W0 uses a lightweight action expert, while Metis and UNIVERSE bypass future-video generation for action prediction~\citep{drivevla_w0,metis,universe}. Inference cost therefore depends on whether the planner requires visual rollout and whether action decoding remains iterative.

\subsection{Latent-Predictive World--Action Models}
Latent-predictive WAMs learn future scene representations without video reconstruction, using scene features, compact tokens, or BEV states as prediction targets~\citep{law,world4drive,latentwam,worldrft,wote,seerdrive}. Their inference paths differ, with DriveFuture conditioning a diffusion planner on predicted future latents~\citep{drivefuture}, whereas a future target can also supervise training without being consumed by the deployed planner. Target choice is a separate question. V-JEPA learns spatiotemporal video features through latent prediction, DINOv3 learns image features, and Drive-JEPA adapts V-JEPA representations to driving~\citep{vjepa,assran2025vjepa2,mur-labadia_v-jepa_2026,dinov3,wang_drive-jepa_2026}. JEWAM compares future-state targets under a shared world--action setup, using the best-performing V-JEPA-based target in the evaluated set, and predicts the full trajectory in one forward pass without future-state rollout or iterative denoising.

\section{Method}

\subsection{Problem Formulation}

At decision step $n$, the planner observes historical images $\mathbf{f}_{0:n}$ and the current ego state $e_n$, and predicts a trajectory $\mathbf{a}_{n+1:n+m}$ over $m$ future steps. Each action $a_i=(x_i,y_i,\psi_i)$ is an ego-vehicle BEV pose in the coordinate frame at step $n$. During training, future observations $\mathbf{f}_{n+1:n+m}$ provide additional supervision in representation space; they are unavailable to the deployed planner.

JEWAM learns future-state representations and driving actions within a common world--action framework. Let $\mathbf{z}^{\mathrm{hist}}$ denote the encoded historical context and $\mathbf{z}^{\mathrm{fut}}$ the future representation targets. These symbols denote token sequences, whose temporal granularity depends on the encoder and need not match the action sequence. The joint predictor $\mathcal{M}_{\Theta}$ estimates
\begin{equation}
    \left(\hat{\mathbf{z}}^{\mathrm{fut}},\hat{\mathbf{a}}_{n+1:n+m}\right)
    =\mathcal{M}_{\Theta}\!\left(\mathbf{z}^{\mathrm{hist}},e_n\right).
    \label{eq:jewam_formulation}
\end{equation}
Equation~\ref{eq:jewam_formulation} defines the joint prediction task. Future images supply target representations, not predictor inputs. At deployment, only the action path is retained:
\begin{equation}
    \hat{\mathbf{a}}_{n+1:n+m}
    =\mathcal{M}^{a}_{\Theta}\!\left(\mathbf{z}^{\mathrm{hist}},e_n\right).
    \label{eq:jewam_inference}
\end{equation}
The goal is to learn from future observations while predicting the complete trajectory in one forward pass, without future rollout or iterative action generation.

\subsection{Joint World--Action Learning}
\label{sec:joint_learning}

\textbf{Shared representation interface.}
JEWAM comprises a student encoder, a training-only teacher encoder, and a Mixture-of-Transformers (MoT) predictor with future-state and action experts. The encoder choice determines both historical context features and future-state targets. We use this interface to compare ViT, MAE, CroCo v2, DINOv3, and V-JEPA features under a shared joint prediction setup and training budget. The comparison evaluates each representation configuration as a whole, rather than changing future targets while holding context features fixed. Guided by the results in Sec.~\ref{sec:ablations}, the final model uses V-JEPA~2.1 features~\citep{assran2025vjepa2,mur-labadia_v-jepa_2026}. Additional details of the representation comparison are given in Appendix~\ref{app:representation_interface}.

\begin{figure*}[t]
    \centering
    \includegraphics[width=\textwidth]{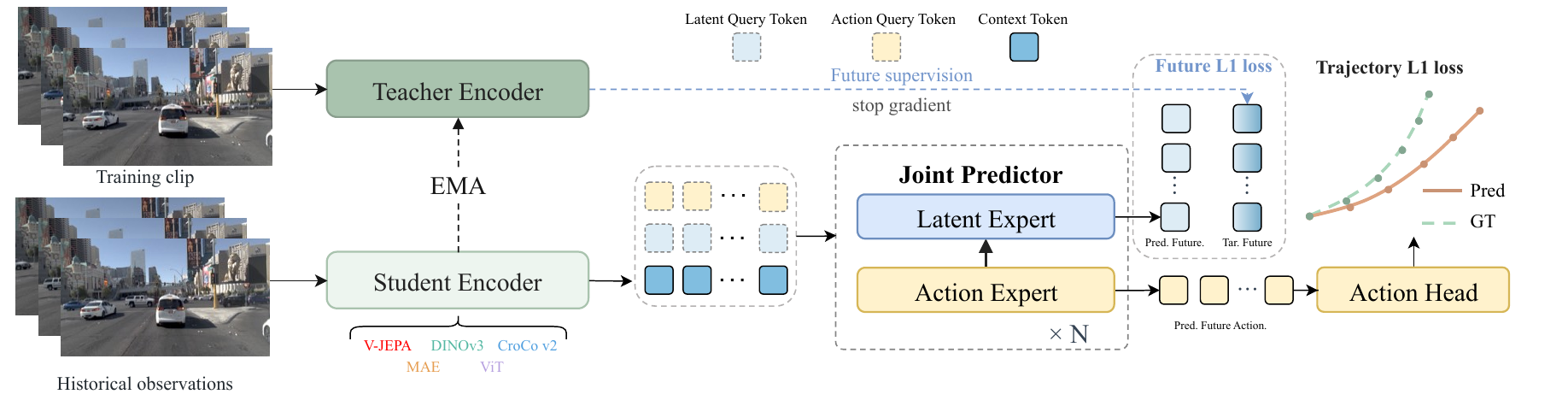}
    \vspace{-4pt}
    \caption{JEWAM's joint training framework. The student encoder supplies historical context, the EMA teacher constructs stopped-gradient future-state targets, and the MoT predictor learns future representations and full-horizon actions. At deployment, the teacher and future-state prediction branch are removed and the action path predicts the complete trajectory in one forward pass.}
    \label{fig:jewam_pipeline}
    \vspace{-6pt}
\end{figure*}

\textbf{Context and supervision.}
The student encoder $E_{\theta}$ processes historical observations. The teacher $E_{\bar{\theta}}$ is initialized from the student and updated by an exponential moving average of its parameters. It encodes the complete training clip, from which we select the token positions $\mathcal{I}_{\mathrm{fut}}$ corresponding to the future supervision interval:
\begin{equation}
    \mathbf{z}^{\mathrm{hist}}=E_{\theta}\!\left(\mathbf{f}_{0:n}\right),
    \qquad
    \mathbf{z}^{\mathrm{fut}}=\operatorname{sg}\!\left(
        \left[E_{\bar{\theta}}\!\left(\mathbf{f}_{0:n+m}\right)\right]_{\mathcal{I}_{\mathrm{fut}}}
    \right).
    \label{eq:jewam_encoders}
\end{equation}
The stop-gradient operator $\operatorname{sg}$ blocks gradients through the teacher. All compared encoders process temporal observations with causal attention. The student sees only historical images; the teacher's future representations are used only as training targets.

\textbf{V-JEPA instantiation.}
The selected V-JEPA encoder uses spatiotemporal rotary positional encoding (RoPE)~\citep{su2024roformer} and causal attention over latent temporal positions. Each two-frame tubelet becomes one latent time step, so temporal causality is defined at this granularity. With four historical and eight future frames, the encoder represents two historical and four future tubelet positions, while the planner predicts eight future BEV poses. The MoT predictor augments projected context tokens with learnable future-state tokens and action queries. The latent stream uses 3D RoPE over time, height, and width. The action stream uses 2D RoPE over latent time and the action index within each tubelet, aligning its two poses per latent interval with the future-state tokens.

\textbf{Joint predictor and supervision.}
Each MoT block uses expert-specific normalization, query-key-value projections, output projections, and MLP parameters, with shared attention over the merged token sequence. Following Metis~\citep{metis}, the attention mask permits future-state queries to read action keys and values, while blocking action queries from reading future-state keys and values. Both branches can access historical context and ego-state conditioning. This asymmetric routing is designed to transfer supervision through joint training while supporting an action path that can run without future-state tokens.

The future-state head predicts teacher representations, and the action head predicts normalized BEV poses. We jointly optimize the L1 future-state and action losses:
\begin{equation}
    \begin{gathered}
        \mathcal{L}_{l}=\left\|\hat{\mathbf{z}}^{\mathrm{fut}}-\mathbf{z}^{\mathrm{fut}}\right\|_{1},
        \qquad
        \mathcal{L}_{a}=\left\|\hat{\mathbf{a}}_{n+1:n+m}-\mathbf{a}_{n+1:n+m}\right\|_{1},\\
        \mathcal{L}_{\mathrm{JEWAM}}=\mathcal{L}_{l}+\mathcal{L}_{a}.
    \end{gathered}
    \label{eq:jewam_losses}
\end{equation}

\subsection{Single-Pass Action Inference}
\label{sec:action_inference}

At inference, JEWAM encodes historical observations and predicts all future BEV poses together using the action queries and action head. The EMA teacher, future-state queries, and future-state head are omitted. One forward pass refers to predicting the complete trajectory from the observed context without autoregressive rollout or iterative denoising. The training-branch ablation measures the benefit of future supervision, and the same-checkpoint inference ablation tests whether planning performance is retained when future-state queries are removed (Sec.~\ref{sec:ablations}).

\section{Experiments}

\subsection{Experimental Setup}
\paragraph{Benchmark and Metrics.}
We evaluate JEWAM on NAVSIM~\citep{navsim,navsimv2}, which is built on OpenScene, 
a 2\,Hz redistribution of the nuPlan dataset~\citep{nuplan}. 
We train on the official \texttt{navtrain} split and report EPDMS on NAVSIM~v2
\texttt{navtest} and \texttt{navhard}. For NAVSIM~v2,
we use the corrected official evaluator with human-behavior penalty filtering, 
while \texttt{navhard} follows the two-stage pseudo-closed-loop evaluation protocol. 
All scores are reported as percentages, with higher values indicating better performance. Scores and their differences are rounded independently to two decimal places. 

\paragraph{Implementation Details.}
JEWAM takes 12 front-view frames at 2\,Hz with a spatial resolution of $240\times320$, 
using the first four frames as historical context and the remaining eight frames as future supervision. 
The visual encoder is initialized from the V-JEPA~2.1 ViT-G checkpoint, 
and its exponential-moving-average teacher is updated with a momentum of $0.99925$. 
We train all models for 20{,}000 optimization steps on 8 NVIDIA A800 GPUs with a global batch size of 128.
We use AdamW with a weight decay of $0.02$, set the learning rates of the encoder and predictor to $5\times10^{-5}$ and $1\times10^{-4}$, 
respectively, and apply a cosine schedule with 2{,}000 warm-up steps. 
Unless otherwise specified, all variants use the same data, optimization settings, prediction horizon, and training budget.

We compare JEWAM with traditional end-to-end, vision-language-action (VLA), 
and world-model-based planners. 
Results on NAVSIM~v2 \texttt{navtest} and \texttt{navhard} evaluate overall planning quality
and performance under the challenging two-stage protocol, respectively.

\begin{figure}[H]
    \centering
    \includegraphics[width=0.9\textwidth]{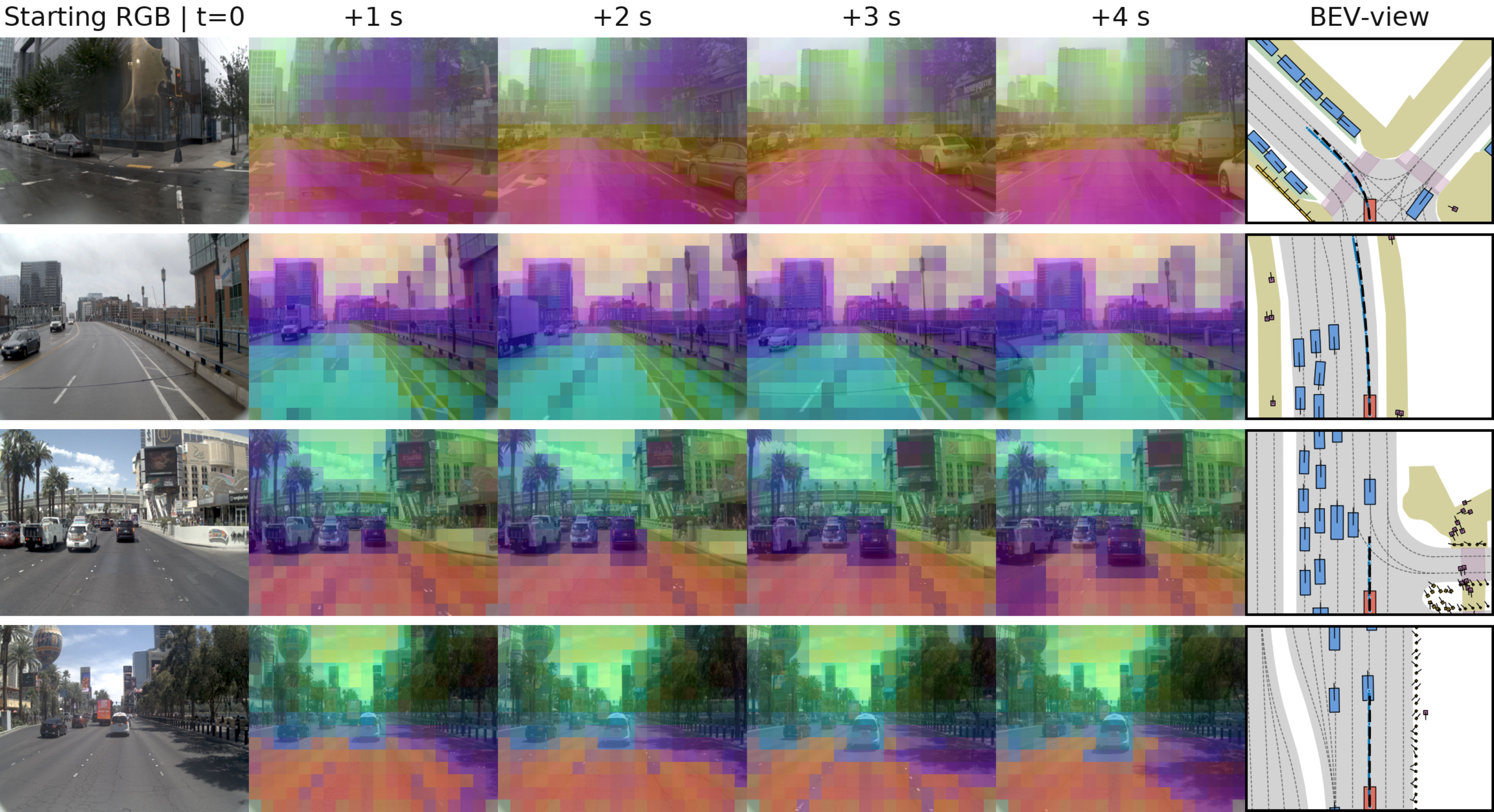}
    \caption{PCA analysis of predicted future-state representations and BEV visualization of ego trajectories.}
    \label{fig:future_state_prediction}
\end{figure}

\subsection{Main Results}

On NAVSIM~v2 \texttt{navtest}, JEWAM achieves 90.98 EPDMS, the highest score among the methods in Table~\ref{tab:navsim_v2}, outperforming both video-generative and latent-predictive WAM baselines. It also surpasses the strongest listed VLA planner, DriveFine, which achieves 89.70 EPDMS~\citep{drivefine}. JEWAM obtains these results using action-only inference.

\begin{table}
    \centering
    \caption{Comparison on NAVSIM v2 \texttt{navtest}. $^*$ denotes reinforcement-learning training.}
    \label{tab:navsim_v2}
    \setlength{\tabcolsep}{2.0pt}
    \resizebox{\linewidth}{!}{%
    \begin{tabular}{l|ccccccccc|c}
        \toprule
        Method & NC $\uparrow$ & DAC $\uparrow$ & DDC $\uparrow$ & TLC $\uparrow$ &
        EP $\uparrow$ & TTC $\uparrow$ & LK $\uparrow$ & HC $\uparrow$ & EC $\uparrow$ & EPDMS $\uparrow$ \\
        \midrule
        \multicolumn{11}{c}{\textit{Traditional E2E Planners}} \\
        TransFuser~\citep{transfuser} & 96.90 & 89.90 & 97.80 & 99.70 & 87.10 & 95.40 & 92.70 & 98.30 & 87.20 & 76.70 \\
        DiffusionDrive~\citep{liao_diffusiondrive_2025} & 98.20 & 95.90 & 99.40 & 99.80 & 87.50 & 97.30 & 96.80 & 98.30 & 87.70 & 84.50 \\
        \midrule
        \multicolumn{11}{c}{\textit{VLA-based Planners}} \\
        ReCogDrive$^*$~\citep{recogdrive} & 98.30 & 95.20 & 99.50 & 99.80 & 87.10 & 97.50 & 96.60 & 98.30 & 86.50 & 83.60 \\
        SGDrive~\citep{sgdrive} & 98.60 & 94.30 & 99.50 & 99.90 & 86.00 & 97.90 & 96.10 & 98.30 & 85.90 & 86.20 \\
        DriveFine$^*$~\citep{drivefine} & 98.70 & 97.30 & 99.50 & 99.80 & 88.70 & 97.80 & 97.70 & 98.40 & 83.80 & 89.70 \\
        \midrule
        \multicolumn{11}{c}{\textit{World-model / WAM-based Planners}} \\
        DriveVLA-W0~\citep{drivevla_w0} & 98.50 & 99.10 & 98.00 & 99.70 & 86.40 & 98.10 & 93.20 & 97.90 & 58.90 & 86.10 \\
        DriveLaW~\citep{drivelaw} & 98.70 & 96.90 & 99.60 & 99.80 & 87.50 & 98.30 & 97.60 & 98.40 & 77.40 & 88.80 \\
        Latent-WAM~\citep{latentwam} & 98.10 & 97.30 & 99.60 & 99.80 & 87.70 & 97.30 & 97.60 & 98.10 & 87.30 & 89.30 \\
        DriveWAM~\citep{drivewam} & 98.30 & 98.10 & 99.70 & 99.80 & 88.00 & 97.60 & 98.10 & 98.40 & 88.90 & 90.50 \\
        \textbf{JEWAM (Ours)} & 99.20 & 98.10 & 99.70 & 99.90 & 87.10 & 98.80 & 97.90 & 98.30 & 83.50 & \textbf{90.98} \\
        \bottomrule
    \end{tabular}
    }
\end{table}

Beyond planning scores, we use PCA to inspect the future-state latents estimated when JEWAM's future-state branch is enabled (Figure~\ref{fig:future_state_prediction}). On four selected \texttt{navtest} scenes, predicted latent maps at $+1$ to $+4$\,s are projected using one PCA basis within each scene and overlaid on the corresponding recorded RGB frames. The projections retain spatially coherent regions as the road layout and nearby traffic evolve; in the fourth scene, surrounding vehicles change position and apparent size while the predicted maps preserve distinct regions around them. The BEV panels also show predicted ego trajectories close to the recorded paths under identical spatial bounds. These qualitative observations show that the feed-forward model can estimate structured future-state representations in a single pass, without generating future RGB frames or iterative denoising. We enable the future-state branch only for this visualization; the planning scores above use action-only inference.

NAVSIM~v2 \texttt{navhard} scores both the initial scene and precomputed follow-up scenes near the first-stage endpoint, testing planning under shifted observations through a two-stage pseudo-closed-loop protocol~\citep{navsimv2}. JEWAM attains the highest final EPDMS among the methods in Table~\ref{tab:navhard}, reaching \textbf{39.86} versus 36.10 for our full-split DriveWAM evaluation~\citep{drivewam}. The corresponding stage scores are 83.30 versus 81.40 in Stage~1 and 46.90 versus 45.20 in Stage~2. JEWAM also exceeds the strongest listed traditional and VLA baselines, DiffusionDrive (27.50) and DriveFine (30.50), on final EPDMS~\citep{liao_diffusiondrive_2025,drivefine}.

The second-stage breakdown makes the comparison with DriveWAM more informative: JEWAM scores higher on no-at-fault collisions (85.50 versus 82.20), time to collision (82.80 versus 77.50), and driving-direction compliance (87.70 versus 85.90). Its ego progress (83.60 versus 87.00), lane keeping (48.00 versus 50.40), and extended comfort (60.50 versus 72.80) are lower, so the advantage does not extend to every component. Together, the final and stage-wise results show stronger aggregate planning performance for the complete JEWAM system on the evaluated \texttt{navhard} protocol, with particularly clear gains in these second-stage safety-related measures. The following ablations examine which design choices contribute to that performance.

\begin{table}
    \centering
    \caption{Comparison on NAVSIM v2 \texttt{navhard}.}
    \label{tab:navhard}
    \setlength{\tabcolsep}{2.0pt}
    \resizebox{\textwidth}{!}{%
    \begin{tabular}{l|ccccccccccc|c}
        \toprule
        Method & Stage & NC $\uparrow$ & DAC $\uparrow$ & DDC $\uparrow$ & TLC $\uparrow$ &
        EP $\uparrow$ & TTC $\uparrow$ & LK $\uparrow$ & HC $\uparrow$ & EC $\uparrow$ &
        S. $\uparrow$ & EPDMS $\uparrow$ \\
        \midrule
        \multicolumn{13}{c}{\textit{Traditional E2E Planners}} \\
        \multirow{2}{*}{TransFuser~\citep{transfuser}} &
        S1 & 96.20 & 79.50 & 99.10 & 99.50 & 84.10 & 95.10 & 94.20 & 97.50 & 79.10 & -- & \multirow{2}{*}{23.10} \\
        & S2 & 77.70 & 70.20 & 84.20 & 98.00 & 85.10 & 75.60 & 45.40 & 95.70 & 75.90 & -- & \\
        \multirow{2}{*}{DiffusionDrive~\citep{liao_diffusiondrive_2025}} &
        S1 & 96.80 & 86.00 & 98.80 & 99.30 & 84.00 & 95.80 & 96.70 & 97.60 & 79.60 & -- & \multirow{2}{*}{27.50} \\
        & S2 & 80.10 & 72.80 & 84.40 & 98.40 & 85.90 & 76.60 & 46.40 & 96.30 & 72.80 & -- & \\
        \midrule
        \multicolumn{13}{c}{\textit{VLA-based Planners}} \\
        \multirow{2}{*}{SGDrive~\citep{sgdrive}} &
        S1 & 95.80 & 87.60 & 97.80 & 99.80 & 84.40 & 94.70 & 92.90 & 97.80 & 28.90 & -- & \multirow{2}{*}{25.50} \\
        & S2 & 79.40 & 65.40 & 79.10 & 98.90 & 88.90 & 75.30 & 42.70 & 96.40 & 29.60 & -- & \\
        \multirow{2}{*}{ReCogDrive~\citep{recogdrive}} &
        S1 & 96.40 & 78.90 & 98.70 & 99.80 & 82.60 & 95.60 & 94.40 & 97.60 & 74.20 & -- & \multirow{2}{*}{25.70} \\
        & S2 & 80.20 & 65.00 & 82.40 & 98.70 & 85.20 & 76.90 & 43.80 & 96.60 & 71.80 & -- & \\
        \multirow{2}{*}{DriveFine~\citep{drivefine}} &
        S1 & 97.60 & 90.00 & 99.10 & 99.30 & 84.90 & 96.70 & 97.30 & 97.60 & 72.00 & -- & \multirow{2}{*}{30.50} \\
        & S2 & 82.10 & 71.30 & 84.80 & 98.40 & 88.10 & 74.30 & 47.20 & 96.80 & 72.80 & -- & \\
        \midrule
        \multicolumn{13}{c}{\textit{World-model / WAM-based Planners}} \\
        \multirow{2}{*}{DriveVLA-W0~\citep{drivevla_w0}} &
        S1 & 96.80 & 83.30 & 99.00 & 99.60 & 84.60 & 95.30 & 96.40 & 97.60 & 78.20 & -- & \multirow{2}{*}{24.40} \\
        & S2 & 76.80 & 64.30 & 79.90 & 98.30 & 89.20 & 75.00 & 46.80 & 95.80 & 53.10 & -- & \\
        \multirow{2}{*}{DriveLaW~\citep{drivelaw}} &
        S1 & 97.30 & 89.10 & 99.20 & 99.60 & 84.30 & 97.10 & 96.20 & 97.80 & 67.60 & -- & \multirow{2}{*}{30.60} \\
        & S2 & 82.50 & 67.60 & 83.50 & 98.10 & 84.80 & 78.50 & 45.80 & 96.40 & 57.30 & -- & \\
        \multirow{2}{*}{DriveWAM~\citep{drivewam}} &
        S1 & 97.20 & 92.40 & 99.70 & 99.30 & 84.60 & 95.80 & 98.20 & 97.80 & 81.30 & 81.40 & \multirow{2}{*}{36.10} \\
        & S2 & 82.20 & 76.40 & 85.90 & 98.30 & 87.00 & 77.50 & 50.40 & 95.20 & 72.80 & 45.20 & \\
        \multirow{2}{*}{\textbf{JEWAM (Ours)}} &
        S1 & 97.60 & 94.90 & 99.60 & 99.30 & 83.80 & 97.10 & 98.40 & 97.80 & 77.80 & 83.30 & \multirow{2}{*}{\textbf{39.86}} \\
        & S2 & 85.50 & 77.20 & 87.70 & 98.30 & 83.60 & 82.80 & 48.00 & 96.30 & 60.50 & 46.90 & \\
        \bottomrule
    \end{tabular}
    }
\end{table}

Beyond the NAVSIM~v2 evaluations, we also evaluate JEWAM on NAVSIM~v1 \texttt{navtest}, where it achieves 92.08 PDMS, the highest score in our comparison table. Detailed results and comparisons are provided in Appendix~\ref{app:navsim_v1}.

\subsection{Ablation Studies}
\label{sec:ablations}
\begingroup
\raggedbottom
\setlength{\intextsep}{2pt}
\setlength{\abovecaptionskip}{2pt}

We first compare visual representations within the shared world--action framework. We then test whether future-state supervision improves action learning and whether its benefits are retained with action-only inference. Finally, we compare single-pass and iterative predictor formulations. We report NAVSIM~v2 \texttt{navhard} throughout and include \texttt{navtest} results where available.

\noindent\textbf{Representation Choice.} To examine how the representation used for both historical context and future supervision affects planning, we compare ViT~\citep{vit}, MAE~\citep{mae}, CroCo v2~\citep{crocov2}, DINOv3~\citep{dinov3}, and V-JEPA~2.1~\citep{mur-labadia_v-jepa_2026}, using the 300M-parameter ViT-L variant of V-JEPA~2.1 to keep encoder parameter counts comparable. All encoders use causal temporal attention, and all predictors use future-state supervision and asymmetric routing. The shared interface preserves each encoder's temporal tokenization: V-JEPA uses two-frame tubelets, whereas the other encoders use one-frame tokens (Appendix~\ref{app:representation_interface}). Future On/Off evaluates the same checkpoint with or without future-state queries at inference.

\begin{table}[H]
    \centering
    \caption{Latent representation and future-state inference results}
    \label{tab:representation_ablation}
    \small
    \setlength{\tabcolsep}{5pt}
    \begin{tabular}{l|cc|cc}
        \toprule
        & \multicolumn{2}{c|}{Future On} & \multicolumn{2}{c}{Future Off} \\
        Encoder & NavTest & NavHard & NavTest & NavHard \\
        \midrule
        ViT & 85.49 & 28.08 & 85.44 & 28.23 \\
        MAE ViT-L & 87.69 & 33.15 & 87.68 & 33.19 \\
        CroCo v2 ViT-L & 86.58 & 31.67 & 86.59 & 31.87 \\
        DINOv3 ViT-L & 88.48 & 34.04 & 88.51 & 34.43 \\
        \midrule
        V-JEPA-300M ViT-L & \textbf{89.44} & \textbf{38.51} & \textbf{89.50} & \textbf{38.55} \\
        \bottomrule
    \end{tabular}
\end{table}

With causal temporal attention in all encoders and the same asymmetric attention mask in all predictors, DINOv3 is the strongest image-pretrained representation, reaching 88.48/34.04 with future queries and 88.51/34.43 with action-only inference on \texttt{navtest}/\texttt{navhard} (Table~\ref{tab:representation_ablation}). V-JEPA-300M further improves these scores to 89.44/38.51 and 89.50/38.55, yielding gains of 0.96/4.47 and 0.99/4.12 points, respectively. Across all representations, disabling the future path changes results by at most 0.06 on \texttt{navtest} and 0.39 on \texttt{navhard}, without changing their ranking. V-JEPA therefore provides the strongest representation configuration among those evaluated, motivating its use in the final model. Because each encoder supplies both context features and future targets, this result does not isolate the contribution of the target representation or the pretraining objective alone. Its planning advantage is retained with action-only inference.

PCA visualizations provide a qualitative view of the encoder features (Figure~\ref{fig:future_target_pca}). In the selected scenes, V-JEPA forms coherent regions over road surfaces and distinct regions near vehicles, while the other representations show different degrees of spatial separation and image detail. These examples illustrate differences in feature organization; they do not by themselves establish which visual properties cause better planning. The planning comparison provides the quantitative basis for selecting V-JEPA. Appendix~\ref{app:future_target_predictions} additionally visualizes predicted future-state features over the same scene and prediction horizon.

\begin{figure}[H]
    \centering
    \includegraphics[width=\textwidth]{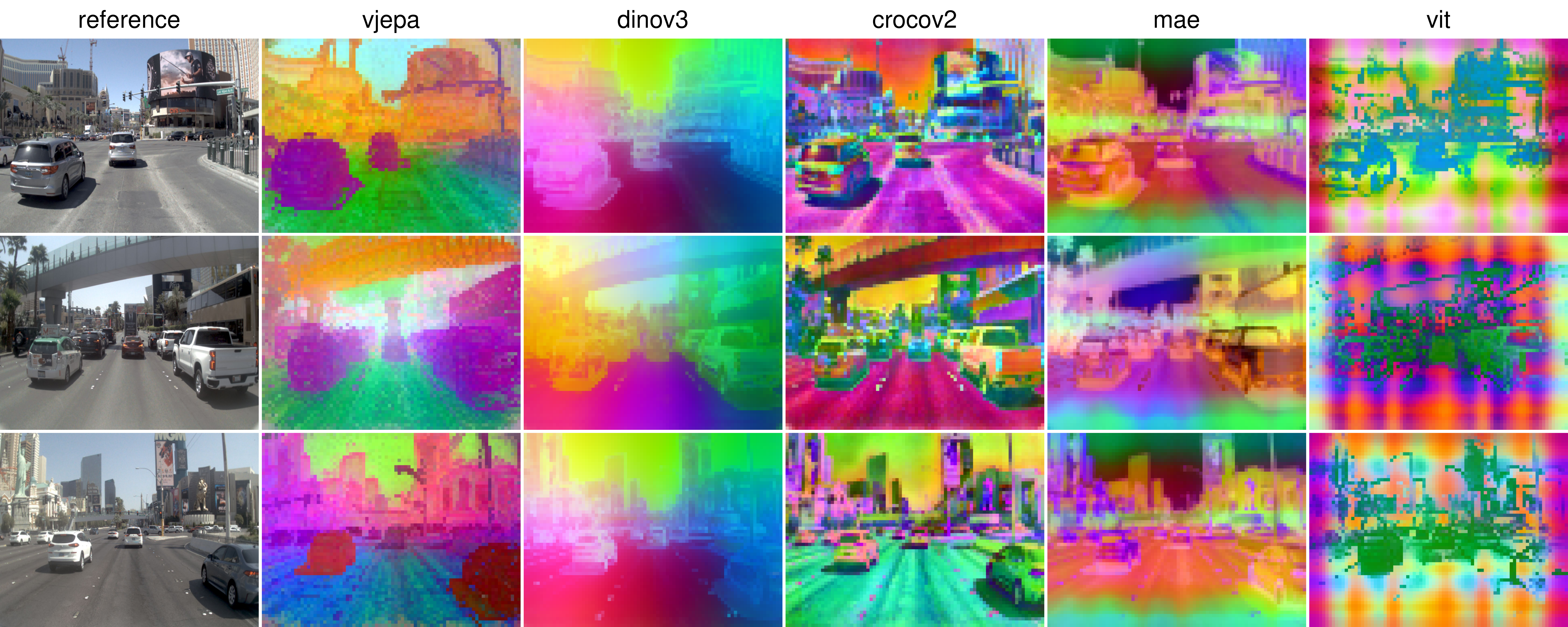}
    \caption{PCA analysis results of features extracted by different encoders across three driving scenes.}
    \label{fig:future_target_pca}
\end{figure}

\noindent\textbf{Future Supervision and Action-Only Inference.} We test whether future-state supervision improves action learning by comparing joint future-state and action training with action-only training under the same data, backbone, optimization, and training budget. Both variants use action-only inference. Joint training improves \texttt{navhard} EPDMS from 33.19 to 39.86, a gain of 6.67 points (Table~\ref{tab:future_supervision}). Thus, the future-state training branch provides useful supervision beyond trajectory labels. This ablation removes future tokens, teacher targets, and the future-state loss together, so the gain belongs to the complete branch rather than the loss alone.

\begin{table}[H]
    \centering
    \begin{minipage}[t]{0.36\textwidth}
        \centering
        \caption{Future-state supervision.}
        \label{tab:future_supervision}
        \small
        \setlength{\tabcolsep}{5pt}
        \begin{tabular}{l|c}
            \toprule
            Training Variant & EPDMS $\uparrow$ \\
            \midrule
            w/o Future & 33.19 \\
            w/ Future & \textbf{39.86} \\
            \bottomrule
        \end{tabular}
    \end{minipage}\hfill
    \begin{minipage}[t]{0.62\textwidth}
        \centering
        \caption{Effect of future-state prediction at inference.}
        \label{tab:future_inference_ablation}
        \small
        \setlength{\tabcolsep}{3pt}
        \begin{tabular}{l|cc}
            \toprule
            Inference Path & NavTest $\uparrow$ & NavHard $\uparrow$ \\
            \midrule
            Action + future state & 90.89 & 39.78 \\
            Action only & \textbf{90.98} & \textbf{39.86} \\
            \bottomrule
        \end{tabular}
    \end{minipage}
\end{table}

We also check whether the jointly trained action predictor needs future-state queries at inference. Removing them from the same checkpoint changes \texttt{navtest} and \texttt{navhard} EPDMS by only $+0.09$ and $+0.09$, respectively (Table~\ref{tab:future_inference_ablation}). These results show that planning performance is retained with action-only inference. They establish preservation of benchmark performance rather than exact numerical identity of the predicted trajectories.

\noindent\textbf{Single-Pass Prediction and Efficiency.} We next examine the predictor formulation to assess whether iterative predictors provide planning gains that justify their inference cost. JEWAM performs joint future-state and action prediction using a feed-forward predictor, avoiding the iterative denoising commonly required by generative formulations. Under the same world--action interface and asymmetric attention mask described in Sec.~\ref{sec:joint_learning}, we compare the feed-forward FF model with two DiT-based variants. FD replaces only the action predictor, while DD replaces both the future-state and action predictors. Detailed architectures, objectives, and training and inference procedures are provided in Appendix~\ref{app:controlled_prediction_variants}.

\begin{table}[H]
    \centering
    \caption{Feed-forward and generative predictor variants. DiT-based variants use 15 denoising steps.}
    \label{tab:predictor_ablation}
    \setlength{\tabcolsep}{5pt}
    \begin{tabular}{l|cc|cc}
        \toprule
        Variant & Future-State Predictor & Action Predictor & NavTest & NavHard \\
        \midrule
        FF & FF & FF & \textbf{90.98} & \textbf{39.86} \\
        FD & FF & DiT & 90.42 & 38.05 \\
        DD & DiT & DiT & 84.56 & 27.43 \\
        \bottomrule
    \end{tabular}
\end{table}

\newpage
\begin{wraptable}{r}{0.43\textwidth}
    \centering
    \caption{Denoising-step sweep.}
    \label{tab:denoising_ablation}
    \small
    \setlength{\tabcolsep}{5pt}
    \begin{tabular}{c|cc}
        \toprule
        Denoising Steps & FD & DD \\
        \midrule
        5  & 36.24 & 24.53 \\
        10 & 37.71 & 26.18 \\
        15 & \textbf{38.05} & \textbf{27.43} \\
        20 & 37.87 & 26.13 \\
        25 & 37.35 & 26.13 \\
        \midrule
        FF (one pass) & \multicolumn{2}{c}{\textbf{39.86}} \\
        \bottomrule
    \end{tabular}
\end{wraptable}

To determine whether iterative generation benefits the action branch alone or the complete joint predictor, we progressively replace the feed-forward experts with DiT-based predictors. Replacing only the action predictor decreases \texttt{navhard} from 39.86 to 38.05 and \texttt{navtest} from 90.98 to 90.42, showing that iterative action denoising provides no planning gain in this setting (Table~\ref{tab:predictor_ablation}). Replacing both predictors further reduces the scores to 27.43 and 84.56, respectively. These results support JEWAM's feed-forward design under the tested implementations and training budget. The variants change both the predictor formulation and its training objective, so this comparison does not isolate iterative sampling as the sole cause of the performance differences. Among the evaluated predictor variants, JEWAM achieves the highest planning scores and the shortest inference time under the same experimental setting, requiring only a single forward pass without iterative denoising.

The remaining question is whether the DiT variants underperform simply because their sampling budget is insufficient. Increasing the budget from 5 to 15 steps improves FD from 36.24 to 38.05 and DD from 24.53 to 27.43, whereas both variants decline at 20 and 25 steps (Table~\ref{tab:denoising_ablation}). Even at their best 15-step setting, FD and DD remain 1.81 and 12.43 points below the one-pass FF score of 39.86, respectively.

\begin{figure}[htbp]
    \centering
    \includegraphics[width=0.65\linewidth]{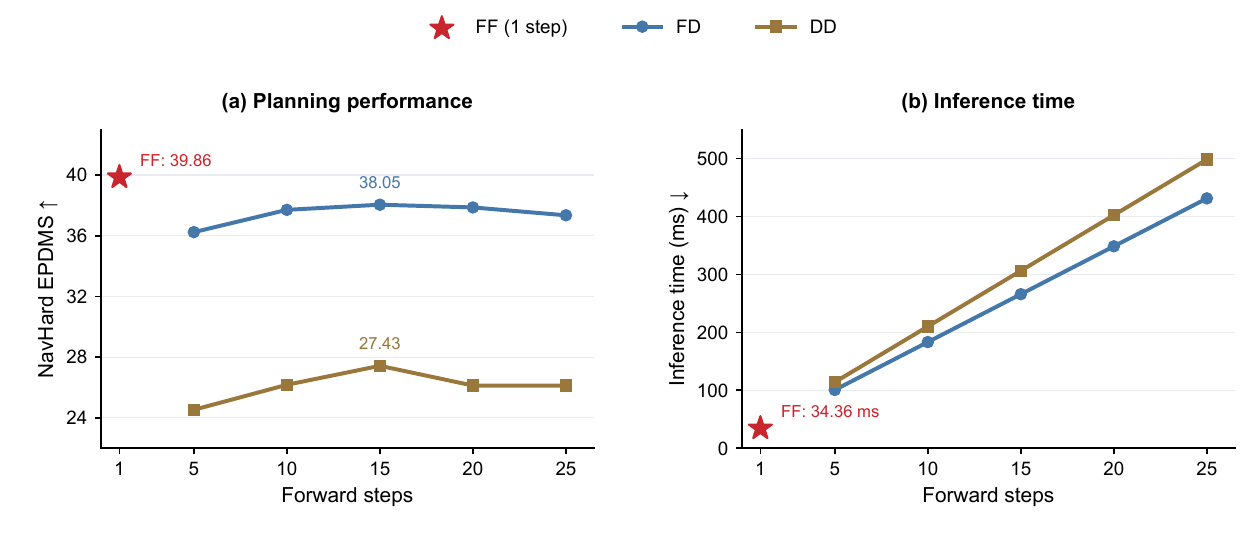}
    \caption{NavHard planning quality versus inference time.}
    \label{fig:predictor_efficiency}
\end{figure}

We further evaluate how planning performance and inference time vary with the number of denoising steps (Figure~\ref{fig:predictor_efficiency}). Increasing the step count substantially raises the inference cost of FD and DD without improving upon their best scores at 15 steps, while the one-pass FF model achieves the highest NavHard EPDMS with the lowest inference time among the evaluated variants.

\endgroup

\section{Conclusion}

We presented JEWAM, a joint-embedding world--action framework for learning from future representations and planning trajectories in one forward pass. Comparing five visual representations within this framework shows that feature choice substantially affects planning, with V-JEPA achieving the strongest results among the evaluated configurations and motivating its adoption in the final model. Controlled ablations show that future-state supervision improves action learning and that the resulting planning performance is retained with action-only inference. Direct full-horizon prediction also outperforms the tested iterative variants under the evaluated training settings. Together, these findings support learning from future observations during training while deploying a single-pass trajectory planner. Our evaluation uses NAVSIM's benchmark protocols; future work will examine how these findings transfer to interactive closed-loop driving.

\section*{AI Use Statement}
We used an AI assistant primarily to polish the manuscript and, for selected
sections, to draft English prose from section and subsection outlines written
by the authors. It also assisted with literature lookup, occasional feedback
on experimental analysis, and a small number of auxiliary testing and
experimental scripts. The authors reviewed and revised the AI-assisted text,
conducted the experiments, and checked the code and results before including
them in the paper. The authors take full responsibility for the final content.

\section*{Reproducibility Statement}
The Experimental Setup subsection describes the NAVSIM data splits and
evaluation protocols, the organization of historical and future frames, and
the model initialization and training settings. The method and appendix provide
further details of the model and experimental variants. Organizing the data,
training the models, and evaluating them according to these specifications
allows the reported experiments and results to be reproduced.
Our project page is available at \url{https://forgetable233.github.io/JEWAM/}.

\bibliography{main}

@inproceedings{navsim,
  title={NAVSIM: Data-Driven Non-Reactive Autonomous Vehicle Simulation and Benchmarking},
  author={Dauner, Daniel and Hallgarten, Marcel and Li, Tianyu and Weng, Xinshuo and Huang, Zhiyu and Yang, Zetong and Li, Hongyang and Gilitschenski, Igor and Ivanovic, Boris and Pavone, Marco and Geiger, Andreas and Chitta, Kashyap},
  booktitle={Advances in Neural Information Processing Systems},
  year={2024},
  url={https://arxiv.org/abs/2406.15349}
}

@inproceedings{nuplan,
  title={Towards Learning-Based Planning: The nuPlan Benchmark for Real-World Autonomous Driving},
  author={Karnchanachari, Napat and Geromichalos, Dimitris and Tan, Kok Seang and Li, Nanxiang and Eriksen, Christopher and Yaghoubi, Shakiba and Mehdipour, Noushin and Bernasconi, Gianmarco and Fong, Whye Kit and Guo, Yiluan and Caesar, Holger},
  booktitle={IEEE International Conference on Robotics and Automation},
  year={2024},
  url={https://arxiv.org/abs/2403.04133}
}

@inproceedings{dit,
  title={Scalable Diffusion Models with Transformers},
  author={Peebles, William and Xie, Saining},
  booktitle={IEEE/CVF International Conference on Computer Vision},
  year={2023},
  url={https://arxiv.org/abs/2212.09748}
}

@inproceedings{flowmatching,
  title={Flow Matching for Generative Modeling},
  author={Lipman, Yaron and Chen, Ricky T. Q. and Ben-Hamu, Heli and Nickel, Maximilian and Le, Matt},
  booktitle={International Conference on Learning Representations},
  year={2023},
  url={https://arxiv.org/abs/2210.02747}
}

@article{su2024roformer,
  title={RoFormer: Enhanced Transformer with Rotary Position Embedding},
  author={Su, Jianlin and Lu, Yu and Pan, Shengfeng and Murtadha, Ahmed and Wen, Bo and Liu, Yunfeng},
  journal={Neurocomputing},
  volume={568},
  pages={127063},
  year={2024},
  doi={10.1016/j.neucom.2023.127063},
  url={https://arxiv.org/abs/2104.09864}
}

@misc{navsimv2,
      title={Pseudo-Simulation for Autonomous Driving}, 
      author={Wei Cao and Marcel Hallgarten and Tianyu Li and Daniel Dauner and Xunjiang Gu and Caojun Wang and Yakov Miron and Marco Aiello and Hongyang Li and Igor Gilitschenski and Boris Ivanovic and Marco Pavone and Andreas Geiger and Kashyap Chitta},
      year={2026},
      eprint={2506.04218},
      archivePrefix={arXiv},
      primaryClass={cs.RO},
      url={https://arxiv.org/abs/2506.04218}, 
}

@article{latentwam,
  title = {Latent-WAM: Latent World Action Modeling for End-to-End Autonomous Driving},
  author = {Wang, Linbo and Zheng, Yupeng and Chen, Qiang and Li, Shiwei and Zhang, Yichen and Xing, Zebin and Zhang, Qichao and Li, Xiang and Qian, Deheng and Yang, Pengxuan and Dong, Yihang and Hao, Ce and Ye, Xiaoqing and han, Junyu and Pan, Yifeng and Zhao, Dongbin},
  journal = {arXiv preprint arXiv:2603.24581 },
  year = {2026},
  doi = {10.48550/arXiv.2603.24581},
  url = {https://arxiv.org/abs/2603.24581}
}

@article{wang_drive-jepa_2026,
  title = {Drive-JEPA: Video JEPA Meets Multimodal Trajectory Distillation for End-to-End Driving},
  author = {Wang, Linhan and Yang, Zichong and Bai, Chen and Zhang, Guoxiang and Liu, Xiaotong and Zheng, Xiaoyin and Long, Xiao-Xiao and Lu, Chang-Tien and Lu, Cheng},
  journal = {arXiv preprint arXiv:2601.22032v1 },
  year = {2026},
  doi = {10.48550/arXiv.2601.22032},
  url = {https://arxiv.org/abs/2601.22032v1}
}

@article{epona,
  title = {Epona: Autoregressive Diffusion World Model for Autonomous Driving},
  author = {Zhang, Kaiwen and Tang, Zhenyu and Hu, Xiaotao and Pan, Xingang and Guo, Xiaoyang and Liu, Yuan and Huang, Jingwei and Yuan, Li and Zhang, Qian and Long, Xiao-Xiao and Cao, Xun and Yin, Wei},
  journal = {arXiv preprint arXiv:2506.24113 },
  year = {2025},
  doi = {10.48550/arXiv.2506.24113},
  url = {https://arxiv.org/abs/2506.24113}
}

@article{mur-labadia_v-jepa_2026,
  title = {V-JEPA 2.1: Unlocking Dense Features in Video Self-Supervised Learning},
  author = {Mur-Labadia, Lorenzo and Muckley, Matthew and Bar, Amir and Assran, Mido and Sinha, Koustuv and Rabbat, Mike and LeCun, Yann and Ballas, Nicolas and Bardes, Adrien},
  journal = {arXiv preprint arXiv:2603.14482 },
  year = {2026},
  doi = {10.48550/arXiv.2603.14482},
  url = {https://arxiv.org/abs/2603.14482}
}

@article{assran2025vjepa2,
  title = {V-JEPA 2: Self-Supervised Video Models Enable Understanding, Prediction and Planning},
  author = {Assran, Mahmoud and Bardes, Adrien and Fan, David and Garrido, Quentin and Howes, Russell and Komeili, Mojtaba and Muckley, Matthew and Rizvi, Ammar and Roberts, Claire and Sinha, Koustuv and Zholus, Artem and Arnaud, Sergio and Gejji, Abha and Martin, Ada and Robert Hogan, Francois and Dugas, Daniel and Bojanowski, Piotr and Khalidov, Vasil and Labatut, Patrick and Massa, Francisco and Szafraniec, Marc and Krishnakumar, Kapil and Li, Yong and Ma, Xiaodong and Chandar, Sarath and Meier, Franziska and LeCun, Yann and Rabbat, Michael and Ballas, Nicolas},
  journal = {arXiv preprint arXiv:2506.09985},
  year = {2025},
  doi = {10.48550/arXiv.2506.09985},
  url = {https://arxiv.org/abs/2506.09985}
}

@article{wan2025,
  title = {Wan: Open and Advanced Large-Scale Video Generative Models},
  author = {{Wan Team}},
  journal = {arXiv preprint arXiv:2503.20314},
  year = {2025},
  doi = {10.48550/arXiv.2503.20314},
  url = {https://arxiv.org/abs/2503.20314}
}

@article{law,
  title = {Enhancing End-to-End Autonomous Driving with Latent World Model},
  author = {Li, Yingyan and Fan, Lue and He, Jiawei and Wang, Yuqi and Chen, Yuntao and Zhang, Zhaoxiang and Tan, Tieniu},
  journal = {arXiv preprint arXiv:2406.08481 },
  year = {2025},
  doi = {10.48550/arXiv.2406.08481},
  url = {https://arxiv.org/abs/2406.08481}
}

@article{transfuser,
  title={TransFuser: Imitation with Transformer-Based Sensor Fusion for Autonomous Driving},
  author={Chitta, Kashyap and Prakash, Aditya and Jaeger, Bernhard and Yu, Zehao and Renz, Katrin and Geiger, Andreas},
  journal={IEEE Transactions on Pattern Analysis and Machine Intelligence},
  volume={45},
  number={11},
  pages={12878--12895},
  year={2023},
  url={https://arxiv.org/abs/2205.15997}
}

@inproceedings{uniad,
  title={Planning-Oriented Autonomous Driving},
  author={Hu, Yihan and Yang, Jiazhi and Chen, Li and Li, Keyu and Sima, Chonghao and Zhu, Xizhou and Chai, Siqi and Du, Senyao and Lin, Tianwei and Wang, Wenhai and Lu, Lewei and Jia, Xiaosong and Liu, Qiang and Dai, Jifeng and Qiao, Yu and Li, Hongyang},
  booktitle={IEEE/CVF Conference on Computer Vision and Pattern Recognition},
  pages={17853--17862},
  year={2023},
  url={https://arxiv.org/abs/2212.10156}
}

@inproceedings{vad,
  title={VAD: Vectorized Scene Representation for Efficient Autonomous Driving},
  author={Jiang, Bo and Chen, Shaoyu and Xu, Qing and Liao, Bencheng and Chen, Jiajie and Zhou, Helong and Zhang, Qian and Liu, Wenyu and Huang, Chang and Wang, Xinggang},
  booktitle={IEEE/CVF International Conference on Computer Vision},
  pages={8340--8350},
  year={2023},
  url={https://arxiv.org/abs/2303.12077}
}

@article{liao_diffusiondrive_2025,
  title = {DiffusionDrive: Truncated Diffusion Model for End-to-End Autonomous Driving},
  author = {Liao, Bencheng and Chen, Shaoyu and Yin, Haoran and Jiang, Bo and Wang, Cheng and Yan, Sixu and Zhang, Xinbang and Li, Xiangyu and Zhang, Ying and Zhang, Qian and Wang, Xinggang},
  journal = {arXiv preprint arXiv:2411.15139 },
  year = {2025},
  doi = {10.48550/arXiv.2411.15139},
  url = {https://arxiv.org/abs/2411.15139}
}

@article{uni-world,
  title = {Uni-World VLA: Interleaved World Modeling and Planning for Autonomous Driving},
  author = {Liu, Qiqi and Xu, Huan and Li, Jingyu and Sun, Bin and Hao, Zhihui and She, Dangen and Zhu, Xiatian and Zhang, Li},
  journal = {arXiv preprint arXiv:2603.27287 },
  year = {2026},
  doi = {10.48550/arXiv.2603.27287},
  url = {https://arxiv.org/abs/2603.27287}
}

@article{drivefuture,
  title={DriveFuture: Future-Aware Latent World Models for Autonomous Driving},
  author={Hong, Yufeng and Zhou, Xiaotian and Li, Yingyan and Zhou, Xiangpo and Liu, Lin and Luo, Yadan and Xu, Shaoqing and Yang, Lei and Song, Ziying},
  journal={arXiv preprint arXiv:2605.09701}, year={2026}, url={https://arxiv.org/abs/2605.09701}
}

@article{metis,
  title={Metis: A Generalizable and Efficient World-Action Model for Autonomous Driving and Urban Navigation},
  author={Li, Jingyu and Liu, Zhe and Hu, Dongnan and Wu, Junjie and Ma, Zipei and Wu, Wenxiao and Han, Chao and Hao, Zhihui and Liu, Zhikang and Zhan, Kun and Deng, Jiankang and Zhu, Xiatian and Zhang, Li},
  journal={arXiv preprint arXiv:2606.15869},
  year={2026},
  url={https://arxiv.org/abs/2606.15869}
}

@article{drivelaw,
  title={DriveLaW: Unifying Planning and Video Generation in a Latent Driving World},
  author={Xia, Tianze and Li, Yongkang and Zhou, Lijun and Yao, Jingfeng and Xiong, Kaixin and Sun, Haiyang and Wang, Bing and Ma, Kun and Chen, Guang and Ye, Hangjun and Liu, Wenyu and Wang, Xinggang},
  journal={arXiv preprint arXiv:2512.23421}, year={2026}, url={https://arxiv.org/abs/2512.23421}
}

@article{sparsedrivev2,
  title={SparseDriveV2: Scoring is All You Need for End-to-End Autonomous Driving},
  author={Sun, Wenchao and Lin, Xuewu and Chen, Keyu and Pei, Zixiang and Li, Xiang and Shi, Yining and Zheng, Sifa},
  journal={arXiv preprint arXiv:2603.29163}, year={2026}, url={https://arxiv.org/abs/2603.29163}
}

@article{drivewam,
  title={DriveWAM: Video Generative Priors Enable Scalable World-Action Modeling for Autonomous Driving},
  author={Shi, Chen and Xu, Jinrui and Shi, Shaoshuai and Sheng, Kehua and Zhang, Bo and Jiang, Li},
  journal={arXiv preprint arXiv:2605.28544},
  year={2026}
}

@inproceedings{worldrft,
  title={WorldRFT: Latent World Model Planning with Reinforcement Fine-Tuning for Autonomous Driving},
  author={Yang, Pengxuan and Lu, Ben and Xia, Zhongpu and Han, Chao and Gao, Yinfeng and Zhang, Teng and Zhan, Kun and Lang, Xianpeng and Zheng, Yupeng and Zhang, Qichao},
  booktitle={Proceedings of the AAAI Conference on Artificial Intelligence},
  year={2026},
  url={https://ojs.aaai.org/index.php/AAAI/article/view/38149}
}

@inproceedings{wote,
  title={End-to-End Driving with Online Trajectory Evaluation via BEV World Model},
  author={Li, Yingyan and Wang, Yuqi and Liu, Yang and He, Jiawei and Fan, Lue and Zhang, Zhaoxiang},
  booktitle={Proceedings of the IEEE/CVF International Conference on Computer Vision},
  year={2025},
  url={https://openaccess.thecvf.com/content/ICCV2025/html/Li_End-to-End_Driving_with_Online_Trajectory_Evaluation_via_BEV_World_Model_ICCV_2025_paper.html}
}

@inproceedings{seerdrive,
  title={Future-Aware End-to-End Driving: Bidirectional Modeling of Trajectory Planning and Scene Evolution},
  author={Zhang, Bozhou and Song, Nan and Li, Jingyu and Zhu, Xiatian and Deng, Jiankang and Zhang, Li},
  booktitle={Advances in Neural Information Processing Systems},
  year={2025},
  url={https://proceedings.neurips.cc/paper_files/paper/2025/hash/0ee633a6ade45eab4276352b3ee79c7a-Abstract-Conference.html}
}

@inproceedings{autovla,
  title={AutoVLA: A Vision-Language-Action Model for End-to-End Autonomous Driving with Adaptive Reasoning and Reinforcement Fine-Tuning},
  author={Zhou, Zewei and Cai, Tianhui and Zhao, Seth and Zhang, Yun and Huang, Zhiyu and Zhou, Bolei and Ma, Jiaqi},
  booktitle={Advances in Neural Information Processing Systems},
  year={2025},
  url={https://proceedings.neurips.cc/paper_files/paper/2025/hash/2843fccca5bedd369a4764848b9bd546-Abstract-Conference.html}
}

@article{explorevla,
  title={ExploreVLA: Dense World Modeling and Exploration for End-to-End Autonomous Driving},
  author={Sheng, Zihao and Ye, Xin and Luo, Jingru and Chen, Sikai and Ren, Liu},
  journal={arXiv preprint arXiv:2604.02714},
  year={2026},
  url={https://arxiv.org/abs/2604.02714}
}

@inproceedings{pwm,
  title={From Forecasting to Planning: Policy World Model for Collaborative State-Action Prediction},
  author={Zhao, Zhida and Fu, Talas and Wang, Yifan and Wang, Lijun and Lu, Huchuan},
  booktitle={Advances in Neural Information Processing Systems},
  year={2025},
  url={https://arxiv.org/abs/2510.19654}
}

@inproceedings{sgdrive,
  title={SGDrive: Scene-to-Goal Hierarchical World Cognition for Autonomous Driving},
  author={Li, Jingyu and Wu, Junjie and Hu, Dongnan and Huang, Xiangkai and Sun, Bin and Hao, Zhihui and Lang, Xianpeng and Zhu, Xiatian and Zhang, Li},
  booktitle={Proceedings of the IEEE/CVF Conference on Computer Vision and Pattern Recognition},
  pages={4032--4042},
  year={2026},
  url={https://openaccess.thecvf.com/content/CVPR2026/html/Li_SGDrive_Scene-to-Goal_Hierarchical_World_Cognition_for_Autonomous_Driving_CVPR_2026_paper.html}
}

@inproceedings{recogdrive,
  title={ReCogDrive: A Reinforced Cognitive Framework for End-to-End Autonomous Driving},
  author={Li, Yongkang and Xiong, Kaixin and Guo, Xiangyu and Li, Fang and Yan, Sixu and Xu, Gangwei and Zhou, Lijun and Chen, Long and Sun, Haiyang and Wang, Bing and Ma, Kun and Chen, Guang and Ye, Hangjun and Liu, Wenyu and Wang, Xinggang},
  booktitle={International Conference on Learning Representations},
  year={2026},
  url={https://proceedings.iclr.cc/paper_files/paper/2026/hash/ff7bf6014f7826da531aa50f4538ee19-Abstract-Conference.html}
}

@article{drivefine,
  title={DriveFine: Refining-Augmented Masked Diffusion VLA for Precise and Robust Driving},
  author={Dang, Chenxu and Ang, Sining and Li, Yongkang and Tian, Haochen and Wang, Jie and Li, Guang and Ye, Hangjun and Ma, Jie and Chen, Long and Wang, Yan},
  journal={arXiv preprint arXiv:2602.14577},
  year={2026},
  url={https://arxiv.org/abs/2602.14577}
}

@inproceedings{drivevla_w0,
  title={DriveVLA-W0: World Models Amplify Data Scaling Law in Autonomous Driving},
  author={Li, Yingyan and Shang, Shuyao and Liu, Weisong and Zhan, Bing and Wang, Haochen and Wang, Yuqi and Chen, Yuntao and Wang, Xiaoman and An, Yasong and Tang, Chufeng and Hou, Lu and Fan, Lue and Zhang, Zhaoxiang},
  booktitle={International Conference on Learning Representations},
  year={2026},
  url={https://proceedings.iclr.cc/paper_files/paper/2026/hash/0d70423f59c5fdd24f0dd3fa52e34623-Abstract-Conference.html}
}

@misc{universe,
      title={UNIVERSE: Unified Video Action Models for Autonomous Driving with Flexible Mask-Modulated Modality Generation}, 
      author={Mengmeng Liu and Diankun Zhang and Jiuming Liu and Jianfeng Cui and Hongwei Xie and Guang Chen and Hangjun Ye and Francesco Nex and Hao Cheng and Michael Ying Yang},
      year={2026},
      eprint={2607.05133},
      archivePrefix={arXiv},
      primaryClass={cs.CV},
      url={https://arxiv.org/abs/2607.05133}, 
}

@misc{driveva,
      title={DriveVA: Video Action Models are Zero-Shot Drivers}, 
      author={Mengmeng Liu and Diankun Zhang and Jiuming Liu and Jianfeng Cui and Hongwei Xie and Guang Chen and Hangjun Ye and Michael Ying Yang and Francesco Nex and Hao Cheng},
      year={2026},
      eprint={2604.04198},
      archivePrefix={arXiv},
      primaryClass={cs.CV},
      url={https://arxiv.org/abs/2604.04198}, 
}

@misc{drivedreamer-policy,
      title={DriveDreamer-Policy: A Geometry-Grounded World-Action Model for Unified Generation and Planning}, 
      author={Yang Zhou and Xiaofeng Wang and Hao Shao and Letian Wang and Guosheng Zhao and Jiangnan Shao and Jiagang Zhu and Tingdong Yu and Zheng Zhu and Guan Huang and Steven L. Waslander},
      year={2026},
      eprint={2604.01765},
      archivePrefix={arXiv},
      primaryClass={cs.CV},
      url={https://arxiv.org/abs/2604.01765}, 
}

@misc{world4drive,
      title={World4Drive: End-to-End Autonomous Driving via Intention-aware Physical Latent World Model}, 
      author={Yupeng Zheng and Pengxuan Yang and Zebin Xing and Qichao Zhang and Yuhang Zheng and Yinfeng Gao and Pengfei Li and Teng Zhang and Zhongpu Xia and Peng Jia and Dongbin Zhao},
      year={2025},
      eprint={2507.00603},
      archivePrefix={arXiv},
      primaryClass={cs.CV},
      url={https://arxiv.org/abs/2507.00603}, 
}

@inproceedings{vit,
      title={An Image Is Worth 16x16 Words: Transformers for Image Recognition at Scale},
      author={Alexey Dosovitskiy and Lucas Beyer and Alexander Kolesnikov and Dirk Weissenborn and Xiaohua Zhai and Thomas Unterthiner and Mostafa Dehghani and Matthias Minderer and Georg Heigold and Sylvain Gelly and Jakob Uszkoreit and Neil Houlsby},
      booktitle={International Conference on Learning Representations},
      year={2021},
      url={https://openreview.net/forum?id=YicbFdNTTy},
}

@inproceedings{mae,
      title={Masked Autoencoders Are Scalable Vision Learners},
      author={Kaiming He and Xinlei Chen and Saining Xie and Yanghao Li and Piotr Doll{\'a}r and Ross Girshick},
      booktitle={Proceedings of the IEEE/CVF Conference on Computer Vision and Pattern Recognition},
      pages={16000--16009},
      year={2022},
}

@inproceedings{crocov2,
      title={{CroCo v2}: Improved Cross-view Completion Pre-training for Stereo Matching and Optical Flow},
      author={Philippe Weinzaepfel and Thomas Lucas and Vincent Leroy and Yohann Cabon and Vaibhav Arora and Romain Br{\'e}gier and Gabriela Csurka and Leonid Antsfeld and Boris Chidlovskii and Jerome Revaud},
      booktitle={Proceedings of the IEEE/CVF International Conference on Computer Vision},
      pages={17969--17980},
      year={2023},
}

@misc{dinov3,
      title={{DINOv3}},
      author={Oriane Sim{\'e}oni and Huy V. Vo and Maximilian Seitzer and Federico Baldassarre and Maxime Oquab and Cijo Jose and Vasil Khalidov and Marc Szafraniec and Seungeun Yi and Micha{\"e}l Ramamonjisoa and Francisco Massa and Daniel Haziza and Luca Wehrstedt and Jianyuan Wang and Timoth{\'e}e Darcet and Th{\'e}o Moutakanni and Leonel Sentana and Claire Roberts and Andrea Vedaldi and Jamie Tolan and John Brandt and Camille Couprie and Julien Mairal and Herv{\'e} J{\'e}gou and Patrick Labatut and Piotr Bojanowski},
      year={2025},
      eprint={2508.10104},
      archivePrefix={arXiv},
      primaryClass={cs.CV},
      url={https://arxiv.org/abs/2508.10104},
}

@misc{vjepa,
      title={Revisiting Feature Prediction for Learning Visual Representations from Video},
      author={Adrien Bardes and Quentin Garrido and Jean Ponce and Xinlei Chen and Michael Rabbat and Yann LeCun and Mahmoud Assran and Nicolas Ballas},
      year={2024},
      eprint={2404.08471},
      archivePrefix={arXiv},
      primaryClass={cs.CV},
      doi={10.48550/arXiv.2404.08471},
      url={https://arxiv.org/abs/2404.08471},
}

@inproceedings{drivinggpt,
      title={DrivingGPT: Unifying Driving World Modeling and Planning with Multi-modal Autoregressive Transformers},
      author={Yuntao Chen and Yuqi Wang and Zhaoxiang Zhang},
      booktitle={Proceedings of the IEEE/CVF International Conference on Computer Vision},
      pages={26890--26900},
      year={2025},
      url={https://arxiv.org/abs/2412.18607},
}

@misc{vavim,
      title={VaViM and VaVAM: Autonomous Driving through Video Generative Modeling},
      author={Florent Bartoccioni and Elias Ramzi and Victor Besnier and Shashanka Venkataramanan and Tuan-Hung Vu and Yihong Xu and Loick Chambon and Spyros Gidaris and Serkan Odabas and David Hurych and Renaud Marlet and Alexandre Boulch and Mickael Chen and {\'E}loi Zablocki and Andrei Bursuc and Eduardo Valle and Matthieu Cord},
      year={2025},
      eprint={2502.15672},
      archivePrefix={arXiv},
      primaryClass={cs.CV},
      doi={10.48550/arXiv.2502.15672},
      url={https://arxiv.org/abs/2502.15672},
}

@misc{fastwam,
      title={Fast-WAM: Do World Action Models Need Test-time Future Imagination?},
      author={Tianyuan Yuan and Zibin Dong and Yicheng Liu and Hang Zhao},
      year={2026},
      eprint={2603.16666},
      archivePrefix={arXiv},
      primaryClass={cs.CV},
      doi={10.48550/arXiv.2603.16666},
      url={https://arxiv.org/abs/2603.16666},
}

@misc{gigaworldpolicy,
      title={{GigaWorld-Policy}: An Efficient Action-Centered World--Action Model},
      author={Angen Ye and Boyuan Wang and Chaojun Ni and Guan Huang and Guosheng Zhao and Hao Li and Hengtao Li and Jie Li and Jindi Lv and Jingyu Liu and Min Cao and Peng Li and Qiuping Deng and Wenjun Mei and Xiaofeng Wang and Xinze Chen and Xinyu Zhou and Yang Wang and Yifan Chang and Yifan Li and Yukun Zhou and Yun Ye and Zhichao Liu and Zheng Zhu},
      year={2026},
      eprint={2603.17240},
      archivePrefix={arXiv},
      primaryClass={cs.CV},
      doi={10.48550/arXiv.2603.17240},
      url={https://arxiv.org/abs/2603.17240},
}

@article{cosmos2025,
  title = {Cosmos World Foundation Model Platform for Physical {AI}},
  author = {{NVIDIA} and Agarwal, Niket and Ali, Arslan and Bala, Maciej and Balaji, Yogesh and Barker, Erik and Cai, Tiffany and Chattopadhyay, Prithvijit and Chen, Yongxin and Cui, Yin and Ding, Yifan and Dworakowski, Daniel and Fan, Jiaojiao and Fenzi, Michele and Ferroni, Francesco and Fidler, Sanja and Fox, Dieter and Ge, Songwei and Ge, Yunhao and Gu, Jinwei and Gururani, Siddharth and others},
  journal = {arXiv preprint arXiv:2501.03575},
  year = {2025},
  url = {https://arxiv.org/abs/2501.03575}
}

@inproceedings{li2026neuworld,
  title = {Walking in the Implicit: Interactive World Exploration via Neural Scene Representation},
  author = {Li, Zhiqi and Dong, Chengrui and Du, Zhenhua and Zhou, Hangning and Qiu, Cong and Qin, Hailong and Yang, Mu and Wei, Dongxu and Liu, Peidong},
  booktitle = {European Conference on Computer Vision (ECCV)},
  year = {2026},
  url = {https://arxiv.org/abs/2606.30045}
}
\bibliographystyle{iclr2027_conference}

\appendix
\clearpage
\raggedbottom
\section{Additional Results and Implementation Details}

\subsection{Additional NAVSIM v1 Results}
\label{app:navsim_v1}

We report PDMS on NAVSIM~v1 \texttt{navtest} in Table~\ref{tab:navsim_v1}.

\begingroup
\setlength{\intextsep}{2pt}
\setlength{\abovecaptionskip}{2pt}
\begin{table}[H]
    \centering
    \caption{Comparison on NAVSIM v1 \texttt{navtest}. Baseline scores are published results under their respective sensor configurations; JEWAM uses a single front-view camera.}
    \label{tab:navsim_v1}
    \small
    \setlength{\tabcolsep}{3pt}
    \begin{tabular}{l|ccccc|c}
        \toprule
        Method & NC $\uparrow$ & DAC $\uparrow$ & EP $\uparrow$ & TTC $\uparrow$ & C $\uparrow$ & PDMS $\uparrow$ \\
        \midrule
        \multicolumn{7}{c}{\textit{Traditional E2E Planners}} \\
        UniAD~\citep{uniad} & 97.80 & 91.90 & 78.80 & 92.90 & 100.00 & 83.40 \\
        TransFuser~\citep{transfuser} & 97.70 & 92.80 & 79.20 & 92.80 & 100.00 & 84.00 \\
        WorldRFT~\citep{worldrft} & 97.80 & 96.80 & 81.70 & 94.00 & 100.00 & 87.80 \\
        DiffusionDrive~\citep{liao_diffusiondrive_2025} & 98.20 & 96.20 & 82.20 & 94.70 & 100.00 & 88.10 \\
        WoTE~\citep{wote} & 98.50 & 96.80 & 81.90 & 94.90 & 99.90 & 88.30 \\
        SeerDrive~\citep{seerdrive} & 98.40 & 97.00 & 83.20 & 94.90 & 99.90 & 88.90 \\
        SparseDriveV2~\citep{sparsedrivev2} & 98.50 & 98.40 & 88.60 & 95.00 & 99.90 & 92.00 \\
        \midrule
        \multicolumn{7}{c}{\textit{VLA-based Planners}} \\
        UniWorldVLA~\citep{uni-world} & 98.70 & 96.70 & 83.20 & 96.10 & 100.00 & 89.40 \\
        DriveDreamer-Policy~\citep{drivedreamer-policy} & 98.40 & 97.10 & 83.50 & 95.10 & 100.00 & 89.20 \\
        AutoVLA~\citep{autovla} & 98.40 & 95.60 & 81.90 & 98.00 & 99.90 & 89.10 \\
        ReCogDrive~\citep{recogdrive} & 97.90 & 97.30 & 87.30 & 94.90 & 100.00 & 90.80 \\
        ExploreVLA~\citep{explorevla} & 98.80 & 98.40 & 83.50 & 96.50 & 99.90 & 90.40 \\
        SGDrive~\citep{sgdrive} & 98.60 & 97.80 & 85.80 & 96.20 & 100.00 & 91.10 \\
        \midrule
        \multicolumn{7}{c}{\textit{World-model / WAM-based Planners}} \\
        Epona~\citep{epona} & 97.90 & 95.10 & 80.40 & 93.80 & 99.90 & 86.20 \\
        PWM~\citep{pwm} & 98.60 & 95.90 & 81.80 & 95.40 & 100.00 & 88.10 \\
        DriveLaW~\citep{drivelaw} & 99.00 & 97.10 & 81.30 & 96.70 & 100.00 & 89.10 \\
        DriveWAM~\citep{drivewam} & 98.30 & 98.10 & 84.30 & 95.20 & 100.00 & 90.10 \\
        DriveVLA-W0~\citep{drivevla_w0} & 98.70 & 99.10 & 83.30 & 95.30 & 99.30 & 90.20 \\
        \textbf{JEWAM (Ours)} & 99.20 & 98.10 & 87.10 & 98.80 & 99.80 & \textbf{92.08} \\
        \bottomrule
    \end{tabular}
\end{table}
\endgroup

On NAVSIM~v1 \texttt{navtest}, JEWAM achieves \textbf{92.08 PDMS}, exceeding SparseDriveV2 by 0.08 points, the strongest compared VLA planner SGDrive by 0.98 points, and the strongest compared WAM planner DriveVLA-W0 by 1.88 points (Table~\ref{tab:navsim_v1})~\citep{sparsedrivev2,sgdrive,drivevla_w0}. JEWAM also reaches 87.10 EP, the highest among the compared WAM-based planners, while maintaining 99.20 NC, 98.10 DAC, and 98.80 TTC. These are cross-method comparisons under the baselines' published sensor settings, rather than a controlled same-input evaluation. NAVSIM~v1 PDMS and NAVSIM~v2 EPDMS use different metric suites, so their absolute values should not be compared directly; JEWAM nevertheless ranks first among the compared methods in all three reported benchmark settings. These results evaluate the complete JEWAM system; the controlled training ablation in the main text provides the evidence for the benefit of future-state supervision.

For the same-checkpoint inference ablation in Table~\ref{tab:future_inference_ablation}, enabling future-state prediction yields 92.10 PDMS on NAVSIM~v1 \texttt{navtest}, while action-only inference yields 92.08 PDMS, a difference of $-0.02$ points when the future-state path is disabled.

\subsection{Representation Comparison Interface}
\label{app:representation_interface}

The representation study changes the encoder supplying both historical context and future-state targets. It compares ViT, MAE ViT-L, CroCo v2 ViT-L, DINOv3 ViT-L, and the 300M-parameter V-JEPA~2.1 ViT-L. The main JEWAM results instead use the larger V-JEPA~2.1 ViT-G initialization. The representation study and the main model results therefore serve different purposes: the former compares feature choices at comparable encoder scales, while the latter evaluates the selected full model.

All variants use four historical frames and eight future supervision frames, with causal temporal attention in the encoder and asymmetric routing in the joint predictor. Historical features are projected into the predictor, and the future-state head predicts targets in the selected representation space. V-JEPA uses two-frame tubelets; the other encoders use one-frame tokens. Thus, the common interface matches the observation and prediction intervals without requiring identical latent sequence lengths. In the V-JEPA instance, the four historical and eight future frames correspond to two historical and four future latent time positions; the one-frame variants retain four and eight positions, respectively. All variants predict the same eight-pose action horizon.

The comparison shares the data, joint prediction setup, optimization settings, and training budget described in the main text. It retains differences in pretrained weights and tokenization, and does not isolate the effects of pretraining data, pretraining objective, or future targets independently. Future On/Off compares inference paths from the same jointly trained checkpoint; it is distinct from removing future supervision during training.

\subsection{Structure of Predicted Future-State Features}
\label{app:future_target_predictions}

\begin{figure}[!t]
    \centering
    \includegraphics[width=\textwidth]{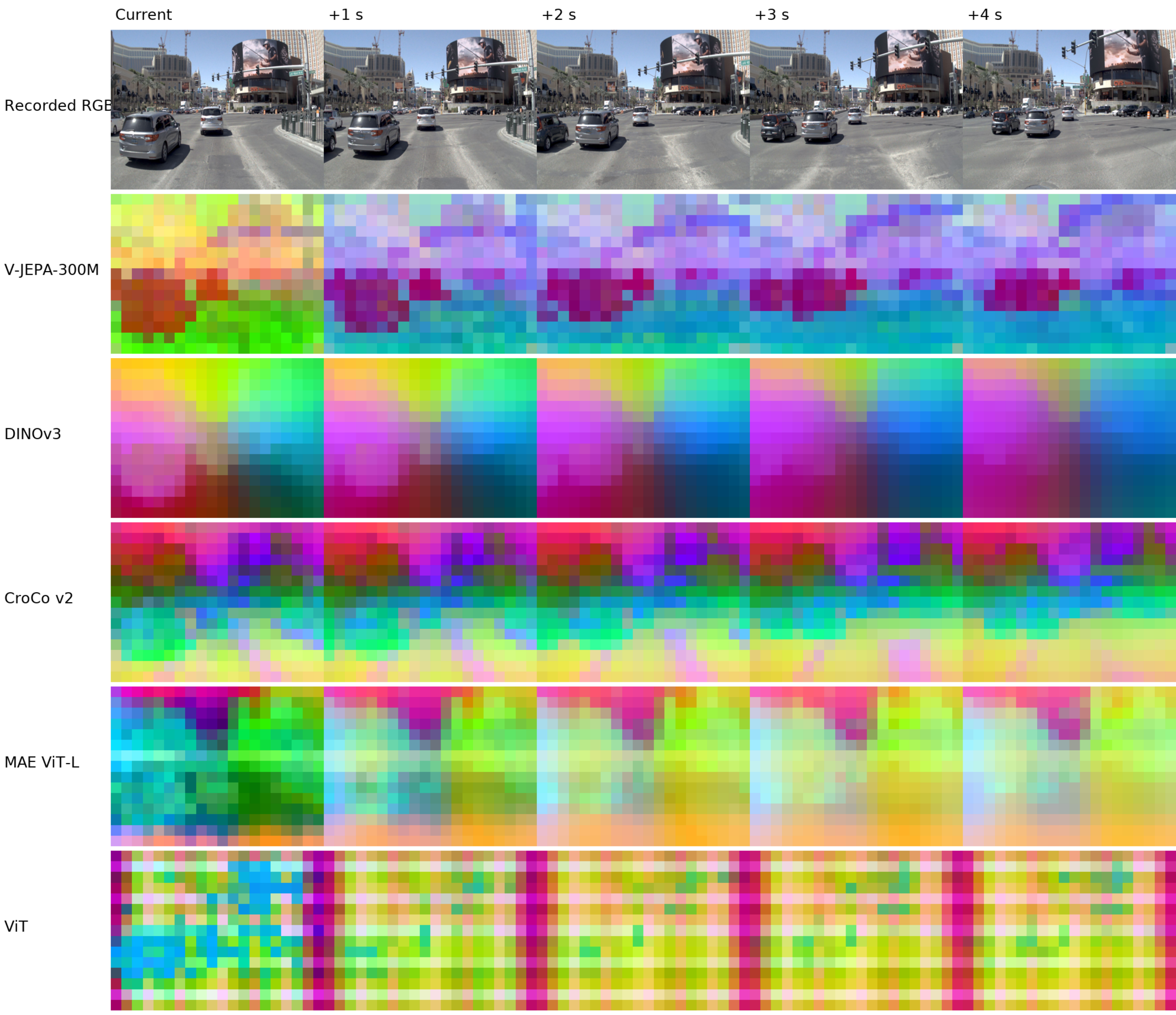}
    \caption{PCA visualization of observed and predicted future-state features in one matched NAVSIM scene. The top row shows recorded RGB frames; the feature rows show the current representation and predictions at $+1$ to $+4$\,s for V-JEPA-300M, DINOv3, CroCo v2, MAE, and ViT. Each model uses one PCA basis and color scale shared across its five time points; colors are not aligned across models.}
    \label{fig:future_target_prediction_009}
\end{figure}

To examine whether the spatial organization of encoder features carries into predicted future states, Figure~\ref{fig:future_target_prediction_009} compares the predicted future-state features of five models on the same NAVSIM scene. All predictions use the same four observed frames and are displayed at one-second intervals over a four-second horizon. For each model, we fit one PCA basis to its current and four predicted feature maps and apply a shared 1st--99th percentile color scale across those time points. PCA bases are independent across models, so colors are not directly comparable across models. V-JEPA-300M uses two-frame latent tubelets, while the other encoders use one-frame tokens sampled at the same displayed times.

In this scene, V-JEPA's predicted maps preserve a distinct roadway region and localized regions around the nearby vehicles as the traffic configuration changes. The other representations show smoother gradients or less clearly separated regions in their predicted maps. This comparison illustrates that V-JEPA features can support structured future-state prediction, complementing the encoder-feature analysis in Figure~\ref{fig:future_target_pca} and the planning results in Table~\ref{tab:representation_ablation}.

\subsection{Controlled Prediction Variants}
\label{app:controlled_prediction_variants}

To compare alternative expert formulations within the MoT predictor, we construct three variants denoted FF, FD, and DD, where the first letter specifies the future-state expert and the second specifies the action expert. F denotes the feed-forward expert used by JEWAM, which maps learnable tokens to its outputs in a single forward pass. D denotes a Diffusion Transformer (DiT) expert that processes noisy tokens in its output space together with a flow timestep~\citep{dit}. The timestep embedding is injected into each D expert through adaptive layer normalization (AdaLN), and the expert is trained using conditional flow matching~\citep{flowmatching}. At inference, each D expert starts from Gaussian noise and iteratively integrates its predicted velocity field. All variants retain the same student and teacher encoders, target future-state representations, ego-state conditioning, prediction horizons, expert dimensions, world--action interaction interface, and asymmetric attention mask described in Sec.~\ref{sec:joint_learning}.

\textbf{FF versus FD.}
FF is the main JEWAM architecture described in Sec.~\ref{sec:joint_learning}, where the future-state and action experts both operate on learnable tokens and are supervised by the L1 objectives in Eq.~\ref{eq:jewam_losses}. FD retains the feed-forward future-state expert and its L1 supervision but replaces the learnable action queries with noisy action tokens processed by a D action expert. During training, we sample action noise $\boldsymbol{\epsilon}_{a}\sim\mathcal{N}(\mathbf{0},\mathbf{I})$ and construct the noisy actions $\tilde{\mathbf{a}}_{\tau}=(1-\tau)\boldsymbol{\epsilon}_{a}+\tau\mathbf{a}_{n+1:n+m}$. The D action expert predicts the corresponding action velocity conditioned on historical latent states and the current ego state, while the future-state expert can attend to the action tokens under the shared asymmetric mask. During inference, FD initializes the action tokens from Gaussian noise and iteratively updates them to generate the action sequence. The FD objective is
\begin{equation}
    \mathcal{L}_{\mathrm{FD}}
    =
    \mathcal{L}_{l}
    +
    \mathbb{E}_{\boldsymbol{\epsilon}_{a},\tau}
    \left[
        \left\|
            v_{\Phi}^{a}\!\left(
                \tilde{\mathbf{a}}_{\tau},
                \tau;
                \mathbf{z}^{\mathrm{hist}},
                e_n
            \right)
            -
            \left(
                \mathbf{a}_{n+1:n+m}
                -\boldsymbol{\epsilon}_{a}
            \right)
        \right\|_{2}^{2}
    \right].
    \label{eq:appendix_fd_loss}
\end{equation}

\textbf{FD versus DD.}
DD retains the D action expert from FD and further replaces the feed-forward future-state expert with a D future-state expert. The target future-state representations produced by the teacher encoder remain unchanged but now define the clean endpoint of a second flow path. We independently sample future-state noise $\boldsymbol{\epsilon}_{l}$ and action noise $\boldsymbol{\epsilon}_{a}$, and construct $\tilde{\mathbf{z}}^{\mathrm{fut}}_{\tau}=(1-\tau)\boldsymbol{\epsilon}_{l}+\tau\mathbf{z}^{\mathrm{fut}}$ and $\tilde{\mathbf{a}}_{\tau}=(1-\tau)\boldsymbol{\epsilon}_{a}+\tau\mathbf{a}_{n+1:n+m}$ using the same flow timestep. Under the same asymmetric mask, the future-state expert attends to both noisy future-state and action tokens, whereas the action expert attends to noisy action tokens but not noisy future-state tokens. Both experts also attend to historical latent states and ego-state conditioning. We denote their predictions by $\hat{\mathbf{v}}_{l,\tau}$ and $\hat{\mathbf{v}}_{a,\tau}$, and the corresponding target velocities by $\mathbf{u}_{l}=\mathbf{z}^{\mathrm{fut}}-\boldsymbol{\epsilon}_{l}$ and $\mathbf{u}_{a}=\mathbf{a}_{n+1:n+m}-\boldsymbol{\epsilon}_{a}$. At inference, both outputs are initialized from Gaussian noise and jointly integrated over the same sampling schedule. The DD objective is
\begin{equation}
    \begin{gathered}
        \mathcal{L}_{\mathrm{DD}}^{l}
        =
        \mathbb{E}_{\boldsymbol{\epsilon}_{l},
        \boldsymbol{\epsilon}_{a},\tau}
        \left[
            \left\|
                \hat{\mathbf{v}}_{l,\tau}-\mathbf{u}_{l}
            \right\|_{2}^{2}
        \right],
        \qquad
        \mathcal{L}_{\mathrm{DD}}^{a}
        =
        \mathbb{E}_{\boldsymbol{\epsilon}_{l},
        \boldsymbol{\epsilon}_{a},\tau}
        \left[
            \left\|
                \hat{\mathbf{v}}_{a,\tau}-\mathbf{u}_{a}
            \right\|_{2}^{2}
        \right], \\
        \mathcal{L}_{\mathrm{DD}}
        =
        \mathcal{L}_{\mathrm{DD}}^{l}
        +\mathcal{L}_{\mathrm{DD}}^{a}.
    \end{gathered}
    \label{eq:appendix_dd_loss}
\end{equation}

\end{document}